\documentclass[10pt,letterpaper]{article}
\usepackage[T1]{fontenc}
\usepackage[utf8]{inputenc}
\usepackage{mathptmx}
\usepackage[scaled=0.9]{helvet}
\usepackage{courier}
\usepackage[textwidth=6.5in,textheight=9in,top=1in,headheight=14pt,headsep=18pt]{geometry}
\usepackage{fancyhdr}
\usepackage{amsmath,amssymb}
\usepackage{graphicx}
\usepackage{booktabs,multirow}
\usepackage[font=small,labelfont=bf]{caption}
\usepackage{subcaption}
\usepackage{placeins}
\usepackage{microtype}
\usepackage[numbers,sort&compress]{natbib}
\usepackage{authblk}
\usepackage{hyperref}
\usepackage{url}

\hypersetup{
colorlinks,allcolors=blue,
pdftitle={ForgeNet: A Deep Learning-Based Surrogate Model for Cold Forging Simulation With Adaptive Remeshing},
pdfauthor={Sachin Saud, Tulsi Shrestha, Bipin Shrestha, Upendra Gautam, Rabin Kunwar, Susil Chhetri, Rachit Rijal, Brajesh Yadav, Saugat Kafley, Rujal Acharya, Shuvangi Adhikari, Romik Gosai, Ken Igeta, Akio Tanaka, Amit Regmi},
pdfkeywords={cold forging, surrogate modeling, adaptive remeshing, neural operator, autoregressive rollout, Transolver}
}

\fancypagestyle{firstpage}{\fancyhf{}\fancyhead[R]{\small\scshape A Preprint}\fancyfoot[C]{\thepage}}

\makeatletter
\renewcommand{\maketitle}{%
\begingroup
\renewcommand\thefootnote{\fnsymbol{footnote}}%
\thispagestyle{firstpage}%
\begin{center}
{\hrule height 2.5pt \vskip 0.2in}
{\LARGE\scshape\@title\par}
{\vskip 0.2in \hrule height 1pt \vskip 0.15in}
{\scshape A Preprint\par}
\vskip 0.2in
{\@author\par}
\end{center}
\@thanks
\endgroup
\setcounter{footnote}{0}}
\renewcommand\section{\@startsection{section}{1}{\z@}{-2.0ex plus -0.5ex minus -.2ex}{1.5ex plus 0.3ex}{\large\bfseries\raggedright}}
\renewcommand\subsection{\@startsection{subsection}{2}{\z@}{-1.8ex plus -0.5ex minus -.2ex}{0.8ex plus .2ex}{\normalsize\bfseries\raggedright}}
\makeatother
\renewenvironment{abstract}{\vskip 0.05in\centerline{\large\scshape Abstract}\vspace{0.5ex}\begin{quote}}{\par\end{quote}\vskip 1ex}

\title{ForgeNet: A Deep Learning-Based Surrogate Model for Cold Forging Simulation With Adaptive Remeshing%
\thanks{Accepted as a technical paper at the ASME 2026 International Mechanical Engineering Congress and Exposition (IMECE2026), Paper No.\ IMECE2026-192769.}}
\author[1,$\dagger$]{Sachin Saud}
\author[1,$\dagger$]{Tulsi Shrestha}
\author[1]{Bipin Shrestha}
\author[1]{Upendra Gautam}
\author[1]{Rabin Kunwar}
\author[1]{Susil Chhetri}
\author[1,4]{Rachit Rijal}
\author[1]{Brajesh Yadav}
\author[1]{Saugat Kafley}
\author[1]{Rujal Acharya}
\author[1]{Shuvangi Adhikari}
\author[1]{Romik Gosai}
\author[3]{Ken Igeta}
\author[1,3]{Akio Tanaka}
\author[1,2,*]{Amit Regmi}
\affil[1]{Accelerated Komputing Pvt.\ Ltd., Bhaktapur, Nepal}
\affil[2]{Carnegie Mellon University, Pittsburgh, PA, USA}
\affil[3]{godelblock Inc., Tokyo, Japan}
\affil[4]{University of Pittsburgh, Pittsburgh, PA, USA}
\affil[$\dagger$]{Joint first authors}
\affil[*]{Corresponding author: \texttt{amit@ank-world.com}}

\date{}

\begin{document}
\maketitle
\begin{abstract}
Cold forging simulation relies on nonlinear FEM to capture large plastic
deformations and high contact pressures, but adaptive remeshing breaks the
node correspondence that standard sequence models require. We address this
by projecting FEM output at every timestep onto a fixed $512 \times 512$
Eulerian grid via Delaunay triangulation with adaptive alpha-shape
filtering and exact barycentric interpolation, converting each remeshed
simulation into a temporally consistent spatial sequence.

On this representation, we train two independent Transolver-based models
on cold forging trajectories generated in ANSYS: a node-type model that
predicts the binary metal/air activity mask, and a stress model that
predicts the equivalent von Mises stress field. We present a framework that combines fixed-grid projection of an
adaptively remeshed simulation with a two-model decomposition treating
boundary evolution and stress evolution as separate prediction problems.
For cold forging surrogates, this combination has not appeared in prior
work to our knowledge.

Prior to full model coupling, isolated autoregressive rollouts demonstrate that both models are highly stable: the node-type model sustains IoU above 0.99 across all 2000 simulation timesteps, and the stress model exhibits bounded MAE drift under 2\% of peak observed stress with $R^2$ value of 0.924. When coupled in full
cascade, this stability does not transfer, and the joint rollout
degrades within the earlier time steps. We identify this coupled
autoregressive instability as the central open problem from this work
and outline directions for follow-up investigation.
\end{abstract}

\begin{quote}
\end{quote}

\section{Introduction}\label{sec:intro}

Cold forging is a widely used manufacturing process for producing
high-strength, near-net-shape components. The process involves large
plastic deformation under high contact pressures, so engineers rely on
nonlinear Finite Element Analysis (FEA) to predict stress distributions,
guide die design, and assess material flow. FEA is, however,
computationally expensive. A single simulation can take hours, and die
design typically requires sweeping over dozens of parameter combinations.
This cost makes direct FEA impractical for iterative optimization.

Computational cost alone would justify a learned surrogate, but cold
forging presents a deeper structural obstacle for data-driven approaches.
As the workpiece deforms plastically, the finite element mesh distorts
until individual elements become too skewed for accurate computation. In
large plastic deformation simulations this mesh distortion is not an
edge case but an inevitability, and the solver is forced to remesh the
part to continue the analysis~\cite{GiraudMoreau2008}. When this happens,
the solver halts, generates a new mesh over the current deformed
geometry, and transfers all state variables from the old mesh to the new
one before continuing~\cite{Kwak2002a}. This cycle repeats many times
within a single simulation. As a result, the mesh topology, including
node IDs, spatial coordinates, and element connectivity, is not stable
across timesteps. Each remesh breaks the correspondence between nodes
from one step to the next.

This poses no difficulty for the FEM solver itself, but it fundamentally
violates the assumptions of most data-driven temporal models. A model
that learns to predict the next stress state from the current one
requires consistent node identities across time, and that consistency
disappears the moment the mesh is regenerated mid-simulation. Standard
approaches that operate directly on mesh data, whether node-based or
graph-based, have no graceful way to handle this.

Existing surrogates for metal forming largely sidestep the issue.
Lehrer et al.~\cite{Lehrer2024} acknowledge that their deep drawing
FEM depends on adaptive remeshing, yet their surrogate maps five process
parameters to a single scalar drawability score. The topology problem
is present in the physics and absent from the model.
More advanced approaches
predict spatial deformation and stress fields, but only at the terminal
state and not across intermediate steps~\cite{Uribe2024, Munzone2024}.
A related line of work integrates FEM with a machine learning surrogate
for step-by-step spatial field prediction in tube hydroforming
\cite{Cheng2024}. However, their model relies on a fixed shell mesh that
merely stretches without restructuring, completely sidestepping the
topology changes inherent to large plastic deformation. The closest
work to full temporal field prediction, SimTubeFormer~\cite{Li2025SimTubeFormer}, demonstrates
step-by-step stress field rollout, but it does so for tube bending,
where mesh topology remains comparatively stable and remeshing is not
a driver of the problem.

\begin{figure}[htbp]
\centering
\includegraphics[width=\linewidth]{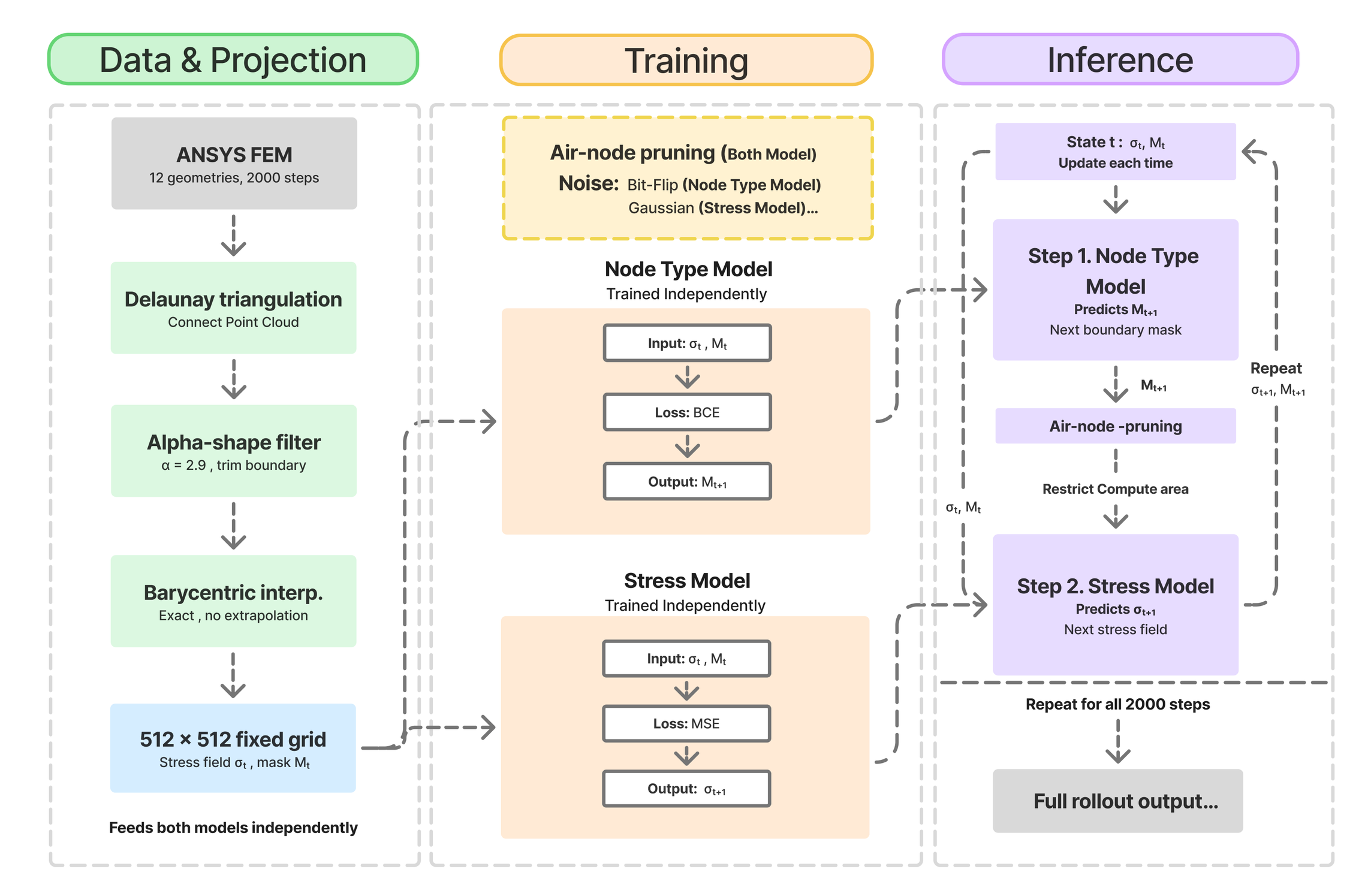}
\caption{ForgeNet pipeline overview: Remeshed FEM outputs are projected onto a fixed Eulerian grid for temporally consistent learning. Independent Transolver models predict boundary mask and equivalent stress, and are cascaded autoregressively for rollout without ground truth.}
\label{fig:forgenet_pipeline}
\end{figure}

This paper addresses the remeshing problem directly. Rather than
learning on the changing mesh, the data is mapped onto a fixed $512 \times 512$
Eulerian grid at every timestep. To define the physical domain boundaries,
we employ the $\alpha$-shape framework \cite{Edelsbrunner1994}, which
extracts a boundary subcomplex from the Delaunay triangulation of the point
set. By tuning the $\alpha$ parameter, the method can effectively filter
and capture the geometric detail of the deforming surface. The result is
temporally consistent spatial data regardless of how many times the
underlying FEM mesh has been regenerated. On top of this fixed-grid
representation, the prediction problem is split into two parts: a node-type
model tracks the evolving metal/air mask at each step, and a stress
model predicts the equivalent von Mises stress field. Both are
attention-based neural operators trained independently. To keep multi-step
rollouts stable, we adapt the noise injection approach of
Pfaff et al.~\cite{Pfaff2021}, injecting calibrated Gaussian noise into the
stress inputs during training so the model learns to recover from its own
accumulated prediction error. Figure~\ref{fig:forgenet_pipeline} shows the
overall ForgeNet workflow and the primary contributions of this work are:
\begin{itemize}
    \item A fixed-grid projection pipeline using Delaunay triangulation
    with a globally consistent alpha-shape threshold, mapping
    irregularly remeshed FEM outputs onto a temporally consistent
    spatial grid for the first time in cold forging surrogate modeling.

    \item A two-model decomposition that separates boundary shape
    prediction from stress field prediction, with each model trained independently.
\end{itemize}

\section{Related Works}\label{sec:related}
\subsection{Adaptive Remeshing in Metal Forming FEA}
Finite element analysis is the standard tool for predicting stress distributions, guiding die design, and assessing material flow in metal forming. In Lagrangian formulations the mesh deforms with the workpiece, which works well until plastic strains become large enough to skew elements past the point of numerical reliability: angles collapse, volumes shrink, and eventually the stiffness matrix becomes ill-conditioned.

Adaptive remeshing is not a contingency but a routine computational necessity in processes with large plastic deformation and damage evolution, performed repeatedly within a single simulation run~\cite{GiraudMoreau2008}. Kwak et al.~\cite{Kwak2002a} illustrate this for a forging simulation: as localized plastic strain accumulates, the solver regenerates the mesh, with element count shifting from 350 to 365 and then to 393 across successive remeshes. As discussed in Section~\ref{sec:intro}, this breaks the node correspondence that standard graph-based sequence models rely on, motivating our fixed-grid projection strategy.

The simulations in this work were produced by a commercial Lagrangian solver with standard adaptive remeshing, and transitioning to a different framework was outside the scope of this study.

\subsection{Surrogate Models for Metal Forming Processes}

Most metal forming surrogates predict scalar outputs such as forming
load, energy consumption, or springback, rather than full spatial
fields. Even when spatial predictions are included, they usually
emphasize geometric displacement instead of internal mechanics.
Uribe et al.~\cite{Uribe2024} build a Proper Orthogonal
Decomposition-based surrogate for single-blow cold upsetting that
predicts deformation fields and energy setpoints, but not internal
stress concentrations.

Lehrer et al.~\cite{Lehrer2024} acknowledge that their deep drawing
FEM depends on adaptive remeshing, yet their surrogate maps five
process parameters to a single scalar drawability score. The topology
problem is present in the physics and absent from the model.

Recent spatial surrogates focus exclusively on terminal states.
Munzone et al.~\cite{Munzone2024} predict final deformed geometries and
stress fields in sheet metal forming, finding that rigid physics
constraints yield higher errors than standard networks. Restricting
prediction to the final configuration discards the path-dependent
history that governs stress development across intermediate steps.

Cheng et al.~\cite{Cheng2024} combine FEM with machine learning for
step-by-step spatial field prediction in tube hydroforming, but their
model relies on a fixed shell mesh that merely stretches without
restructuring, sidestepping the topology changes inherent to large
plastic deformation. Kheirandish et al.~\cite{kheirandish2026} use
Random Forest Regression to surrogate FEM simulations in sheet metal
forming, achieving over 97\% accuracy on nodal displacement
predictions, though the tree-based architecture assumes a fixed mesh
geometry and sheet size, limiting generalization across varying mesh
configurations. While these models represent real advances in field-level prediction, neither framework confronts what happens when the mesh changes mid-sequence.

Public datasets establish reproducible evaluation frameworks for sequential spatial field predictions but frequently assume static mesh connectivity. Panta et al.~\cite{Panta2025} introduce PressNet, a dataset of 150 press-forming simulations across 15 3D die geometries, and benchmark Graph Convolutional Networks against Dynamic GCNs for step-by-step deformation prediction. While their sequential rollout methodology successfully tracks temporal evolution, the models rely on a fixed Lagrangian mesh where nodes stretch without altering physical connectivity. Because the underlying structural graph remains constant, this framework cannot process data from solvers that utilize adaptive remeshing, reinforcing the necessity of standardizing transient domains onto a fixed grid.

\subsection{Graph Neural Networks and Neural Operators}

Graph-based methods avoid the grid entirely, operating on the mesh as it is: mesh nodes become graph nodes, element connectivity becomes graph edges, and a graph neural network learns over this structure. Ferguson et al.~\cite{Ferguson2025} predict terminal stress in 2D porous plates and displacement in 3D geometries using a
Topology-Agnostic Graph U-Net. Because the architecture maps directly
to static final states using fixed graph definitions, it cannot
accommodate continuous sequential remeshing. Similarly, Gassler
et al.~\cite{gassler2025} use a Graph Isomorphism Network to predict
the terminal stamped shape from tooling geometry in a single forward
pass. Both approaches handle geometric diversity across fixed domains
well, but neither handles a domain whose graph structure is destroyed
and rebuilt mid-sequence.

Dynamic graph construction provides an alternative to static
topologies. Sanchez-Gonzalez et al.~\cite{SanchezGonzalez2020} simulate
particle physics by recomputing nearest-neighbor connections at every
step, enabling autoregressive rollouts across thousands of timesteps.
However, continually reconstructing connectivity for dense finite
element meshes is computationally prohibitive, motivating the fixed-grid
rasterization adopted in the present work.

To circumvent the limitations of discrete graph structures, the field has increasingly shifted toward neural operators---architectures designed to learn mappings between function spaces rather than between fixed-dimensional vectors. Prominent baselines include the Fourier Neural Operator \cite{Li2021FNO}, which parameterizes these mappings in the frequency domain, and DeepONet \cite{Lu2021}, which employs a dual-network structure grounded in the universal approximation theorem for operators.
A separate line of work pushes spatial prediction further by tracking
the full von Mises stress field across every step of a forming sequence
rather than only the terminal state~\cite{Li2025SimTubeFormer}. Combining
a U-Net for spatial encoding, a Temporal Convolutional Network for
step-to-step transitions, and a Transformer for long-range attention,
this approach shows that autoregressive full-field prediction across an
entire forming sequence is achievable. The setting, however, is one in
which the underlying mesh stays intact throughout the simulation: tube
bending involves comparatively moderate deformation and does not trigger
remeshing, so the model can operate directly on consistent mesh data
without grid projection or boundary tracking. Cold forging breaks that
assumption, with severe plastic deformation, repeated topology resets,
and the resulting absence of stable node correspondence across time.
None of the surrogates above are constructed for that regime, which is
the gap our work targets.

\subsection{Transolver: Transformer Based Solvers}

The architecture underlying both models in this work is Transolver~\cite{Wu2024}, a transformer-based neural operator for irregular geometries. Operating on a $512 \times 512$ grid, standard self-attention becomes computationally intractable due to its $\mathcal{O}(N^2)$ complexity. Transolver addresses this through a
physics-attention mechanism that groups spatially and physically similar nodes into $S$ learned slices and computes attention across those slice tokens, reducing
complexity to $\mathcal{O}(S^2)$ with $S \ll N$. This grouping also concentrates attention on physically similar regions regardless of spatial distance, which suits the sparse,
geometrically irregular active region on the fixed grid particularly well.

\section{Mechanical Formulation and Dataset Generation}
\subsection{Simulation Setup and Boundary Conditions}\label{sec:setup}
The forging process was modeled using a 2D axisymmetric static structural simulation discretized with hexahedral elements. The mechanical setup involves a workpiece resting on a rigid, stationary lower die. To enforce the strict mechanical constraints of the system, the bottom edges of the lower die are completely fixed to prevent any translation or rotation. The axisymmetric nature of the simulation is maintained by restricting the left edge of the billet from displacing in the X direction.

The workpiece is compressed by a rigid moving upper die. To ensure a strictly vertical compression stroke, this upper die is constrained against X-directional displacement and rotation, and is governed by a prescribed downward Y-displacement of 138 mm. Furthermore, to isolate the internal plastic deformation behavior of the material, the body interaction between the tooling and the billet is modeled as completely frictionless.

For meshing, hexahedral elements were used, with different mesh divisions for different edges: 45 divisions for the vertical edge and 10 divisions for the horizontal edge and the filleted or chamfered section.

\begin{figure}[htbp]
\centering
\includegraphics[width=0.55\linewidth]{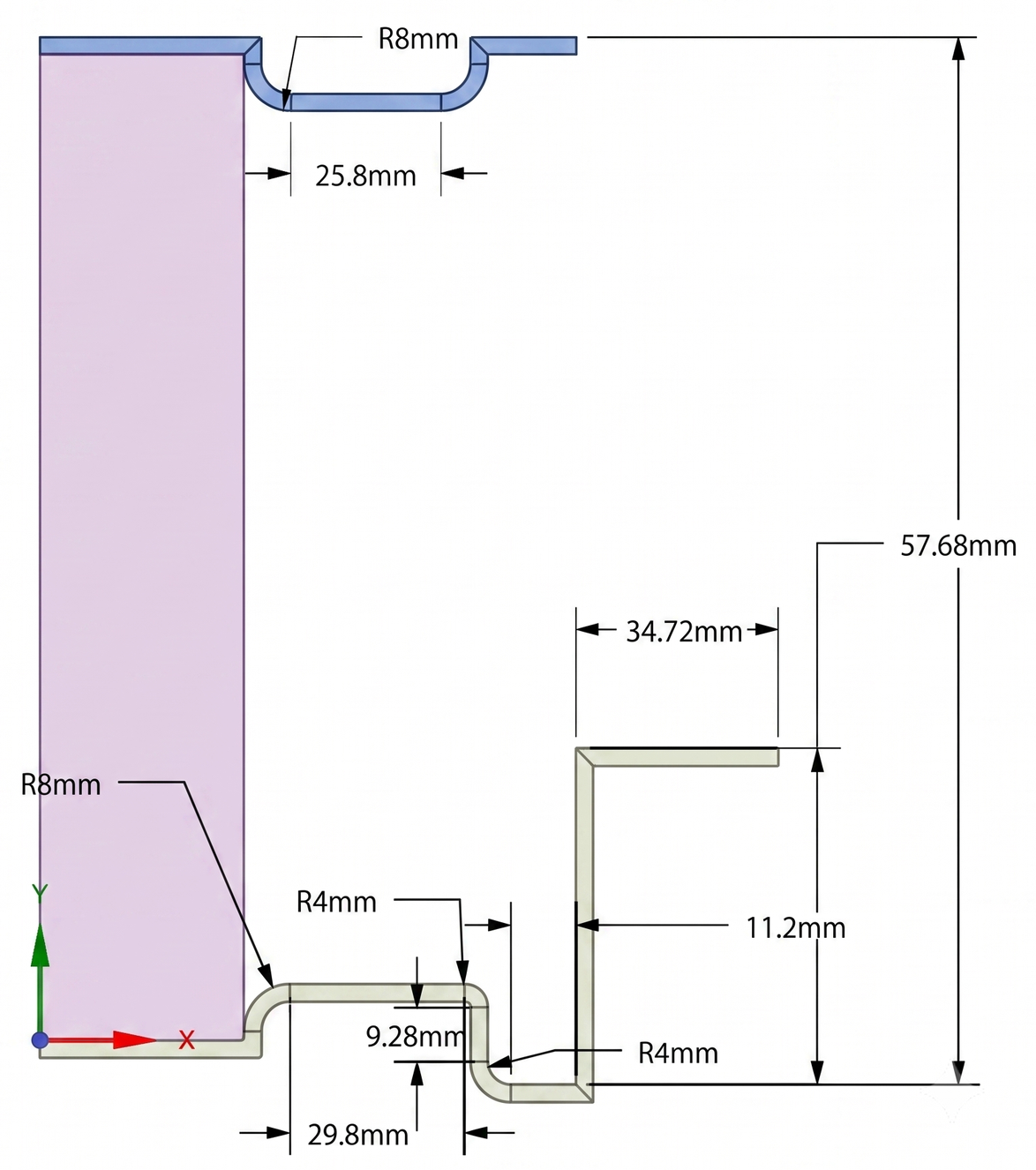}
\caption{Simulation setup}
\label{fig:dimensions_chart}
\end{figure}

The simulation setup was adapted from the ANSYS forging technology showcase example for ring-gear rezoning \cite{ANSYS_TechShowcase_Forging}. Figure~\ref{fig:dimensions_chart} shows the complete engineering dimensions and boundary conditions of the ring-gear forming process utilized in the simulation, where the dimensions of the dies are constant for every simulation. The lower die is always kept fixed, while the initial height of the upper die is varied across simulations. Different parameters were then varied for data generation.

\subsection{Material Constitutive Model}\label{sec:material}

The material model was taken from the ANSYS manual \cite{ANSYS_TechShowcase_Forging} itself, where the workpiece is modeled as an AISI8620 alloy. The elastic domain of the material is defined by the following isotropic properties:

\begin{itemize}
    \item Young's Modulus ($E$) = $200$~MPa
    \item Poisson's Ratio ($\nu$) = $0.30$
\end{itemize}

Once the material passes the elastic limit, the large plastic deformation behavior is governed by a Nonlinear Isotropic Hardening Power Law flow rule:

\begin{equation}
\sigma_f = \sigma_Y + K_{\text{hard}}\varepsilon_p^n
\end{equation}

where $\sigma_f$ represents the true flow stress, $\sigma_Y = 3.854 \times 10^8$~Pa ($\approx 385$~MPa) is the initial yield stress, $\varepsilon_p$ is the equivalent plastic strain, $K_{\text{hard}} = 510$~MPa is the material strength coefficient, and $n = 0.22$ is the strain hardening exponent.

\subsection{Design Space and Parameters}
To ensure robust model training and prevent the surrogate from overfitting to a single shape, a total of 12 distinct simulation datasets were generated. Each simulation captures the full transient forging process across 2000 timesteps.

\begin{figure}[htbp]
\centering
\includegraphics[width=0.55\linewidth]{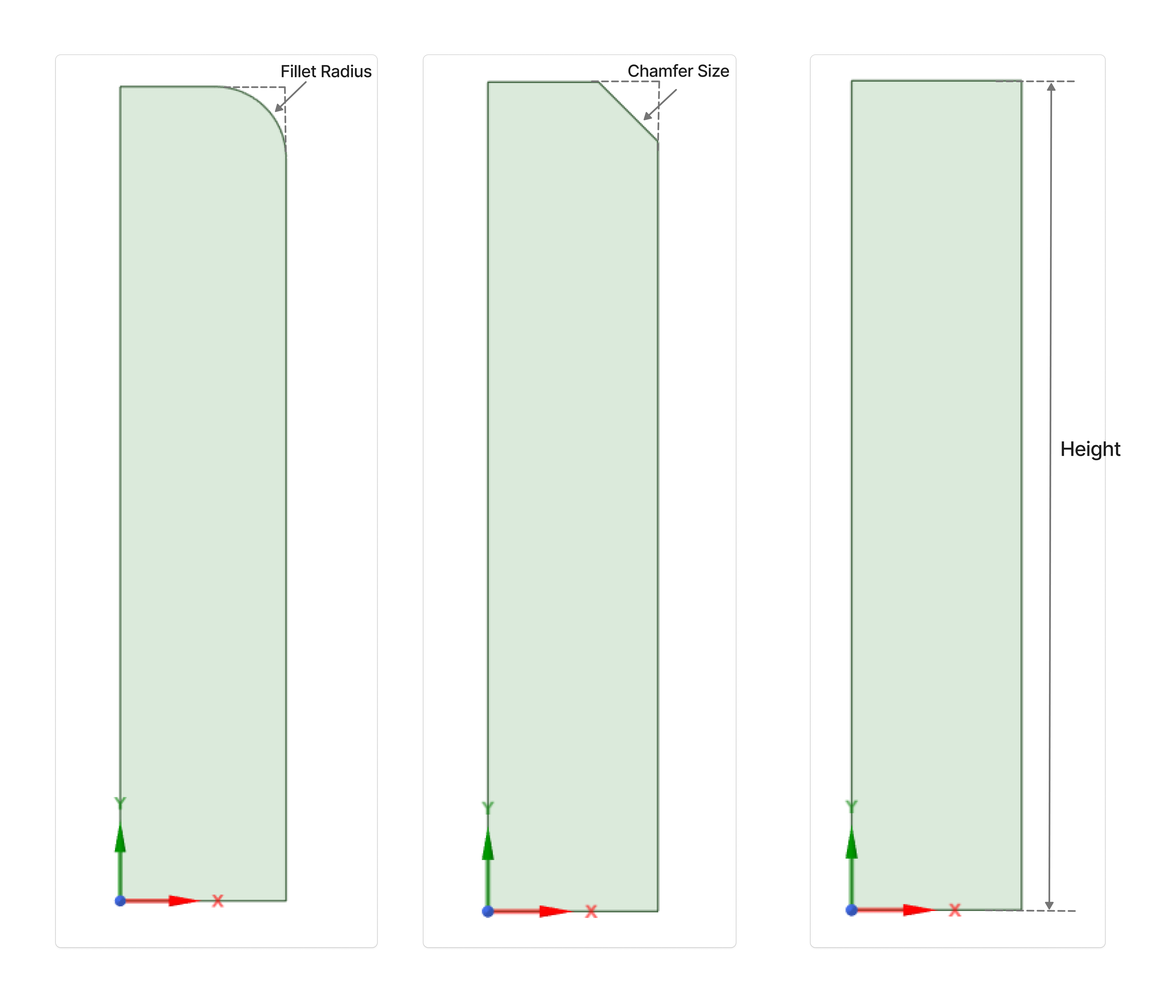}
\caption{Billet Profiles.}
\label{fig:geometries_chart}
\end{figure}

As depicted in Figure~\ref{fig:geometries_chart}, the design space incorporates variations in the initial billet geometry. While the overall baseline height and radius remain constant, the upper edge of the cylindrical billet was modified with differing profiles: fillet radii ranging from 5 mm to 15 mm, and chamfer sizes ranging from 8 mm to 13 mm. This geometric parameterization ensures the network is exposed to a wide variance of localized stress concentrations and distinct material flow patterns during the initial stages of compression. Utilizing these three distinct baseline geometric profiles: flat/cylindrical, filleted, and chamfered is to evaluate the neural network's capacity to generalize across diverse boundary contact regimes. In a 2D axisymmetric forging configuration, modifying the upper outer corner of the raw billet radically alters the initial material flow pathways, localized strain paths, and contact pressure concentration zones the moment the descending upper die establishes initial contact.

\subsection{Data Generation Pipeline}
\begin{figure}[htbp]
\centering
\includegraphics[width=\linewidth]{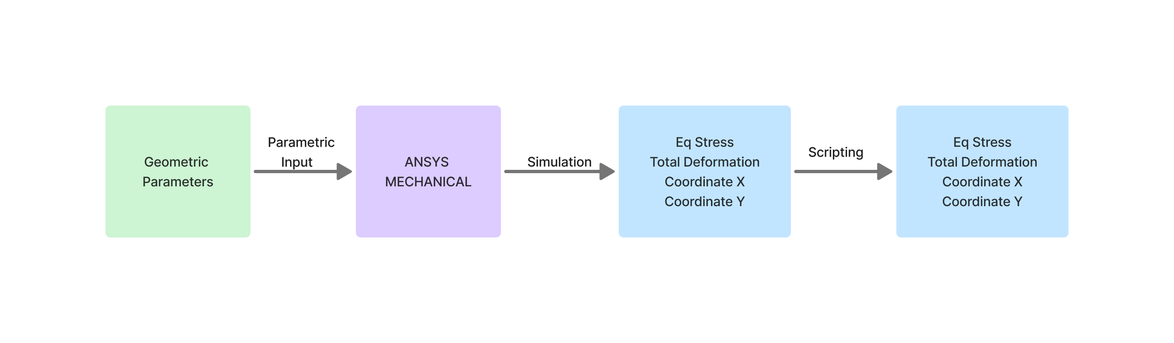}
\caption{Data Generation Pipeline.}
\label{fig:data_generation_pipeline}
\end{figure}

The data were generated using ANSYS 2025 R2 software. The complete pipeline is summarized in Figure~\ref{fig:data_generation_pipeline}.

First, the 2D axisymmetric billets and rigid dies were parametrically modeled in ANSYS SpaceClaim based on the defined fillet and chamfer variations. Following meshing, the boundary conditions and material models (Sections~\ref{sec:setup} and~\ref{sec:material}) were applied.

The transient states were resolved across 2000 steps using the standard implicit solver within ANSYS Mechanical (MAPDL). An implicit framework was chosen over explicit modules like LS-DYNA because cold forging operates under quasistatic conditions with negligible inertial forces.

Because adaptive remeshing continually regenerates the mesh topology, User Defined Results (UDRs) were configured to explicitly track the instantaneous $X$ and $Y$ spatial coordinates of every active node, alongside the equivalent von Mises stress and total deformation.

The nonlinear transient solver evaluated the physical state across 2000 timesteps. To extract this data, a custom Python script within the ANSYS environment iterated through all timesteps, evaluated the UDRs, and exported the raw nodal data into text (\texttt{.txt}) files. This structured output provided the foundational data required for the fixed-grid mapping methodology described in Section~\ref{sec:mapping}.

\section{Fixed-Grid Mapping Methodology for Remeshed Data}\label{sec:mapping}
\subsection{Challenge}
The standard approach to temporal field prediction assumes persistent node identity across timesteps, tracking the same nodes as they deform. Cold forging breaks this assumption. ANSYS outputs node coordinates and stress values after each remesh, but the remeshed connectivity information is not accessible to us. We're left with scattered point clouds and no explicit graph structure.

This creates two problems. First, node identity becomes meaningless: a node labeled ``i'' at step $t$ may occupy a completely different location at step $t+1$. Second, graph neural networks need either persistent node correspondence or explicit edge topology. Rebuilding the mesh graph at every timestep yields a different structure with no way to carry learned embeddings or weights forward.

Rather than force our architecture to match unavailable data, we invert the problem: project the FEM solution onto a fixed spatial grid at each timestep. This shifts the focus from tracking individual nodes to tracking physical fields on a consistent domain. We accomplish this via Delaunay triangulation, boundary extraction, hole filling, and barycentric interpolation, described in detail below.

\subsection{Fixed Grid Projection and Boundary Extraction}
The forming domain is enclosed in a fixed bounding box defined by the
tooling geometry: $x \in [0, 100]$ mm, $y \in [-10, 180]$ mm. This
region is discretized into a $512 \times 512$ regular grid of 262,144
pixels. The grid coordinates are computed once and shared across every
timestep in every simulation. Nothing about the grid changes between steps.

At each timestep, the FEM solver outputs an unstructured point cloud of node coordinates and equivalent stress values.
Delaunay triangulation connects these nodes into a set of non-overlapping triangles covering the convex hull of the
point cloud. The problem is that the workpiece boundary is not convex: as the metal deforms under the die, deep
concavities form at the part edges. Standard triangulation spans these concavities with large, thin triangles that
bridge regions of empty air, placing phantom metal into the grid.

To correct this, we apply an adaptive alpha-shape filter. For each triangle, the longest edge is computed. Any
triangle whose longest edge exceeds the median longest-edge length multiplied by a factor of $\alpha = 2.9$ is classified as
non-physical and discarded.

The threshold of $\alpha = 2.9$ was selected through empirical geometric testing during the preprocessing phase. The multiplier was tightened progressively downward: even at $\alpha = 2.8$, the filter became overly aggressive over portions of the deformation history, discarding valid boundary triangles and eroding the reconstructed workpiece surface. Because such erosion opens onto the exterior air, it cannot be repaired by the interior-hole recovery described below, making it a permanent loss of ground-truth geometry. The value $\alpha = 2.9$ is therefore the tightest threshold that preserved the complete workpiece boundary across every timestep of every simulation. Larger multipliers were not pursued: relaxing the threshold monotonically re-admits the long, thin triangles that bridge the concave air gaps near the die corners, re-introducing phantom metal and progressively erasing the boundary intricacies the filter is designed to protect. Because this alpha-shape filter operates strictly as a data-preparation step to establish the physical ground truth, its selection is structurally independent of the downstream neural network training process.

The $512 \times 512$ resolution was likewise chosen empirically rather than swept as a hyperparameter. At this resolution, the grid captured the geometric intricacies of the deforming boundary and die-contact regions with sufficient fidelity for both models to train effectively. Higher resolutions were not pursued, as they would proportionally increase the active token count per timestep and the on-disk storage required across twelve simulations of 2000 timesteps each, without a clear accuracy benefit for the shapes and deformation scales considered in this work. $512 \times 512$ was therefore adopted as the resolution that balanced geometric fidelity against data volume and training cost.

\subsection{Exact Barycentric Interpolation}
With the metal mask finalized, stress values are mapped to the fixed grid. For each active pixel, we determine which
triangle encloses it. The equivalent stress at that pixel is then computed as a weighted sum of the stress values at
the triangle's three vertices, where the weights reflect the pixel's geometric proximity to each vertex.

This interpolation approach guarantees that output values remain
strictly bounded by the nodal simulation data: there is no extrapolation
and no smoothing.
Sharp, localized stress gradients at the die contact zone are preserved exactly as
they appear in the FEM output. The final product for each timestep is a pair of aligned $512 \times 512$ arrays: an equivalent
stress field and a binary metal/air mask.

\section{Deep Learning Framework and Training Strategy}
The projection pipeline detailed in Section~\ref{sec:mapping} transforms each FEM timestep
into two aligned $512 \times 512$ arrays representing the equivalent stress
field and the binary activity mask. With the data standardized into this
spatial format, the core objective is to predict the system state at timestep
$t+1$ based solely on the state at timestep $t$. This autoregressive
regression task is addressed through a three-stage framework: selecting the
base neural architecture, implementing a temporally stable training strategy,
and extending the inference pipeline for fully autonomous rollout.

\subsection{Sequence Formulation}

Let $\sigma_t \in \mathbb{R}^{512 \times 512}$ denote the equivalent
stress field and $M_t \in \{0,1\}^{512 \times 512}$ the binary activity
mask at timestep $t$. The training objective is to learn two separate
mappings:
\begin{align}
    F_\sigma &: (\sigma_t,\, M_t) \;\rightarrow\; \sigma_{t+1} \\
    F_M      &: (\sigma_t,\, M_t) \;\rightarrow\; M_{t+1}
\end{align}

Both models are trained and evaluated independently, meaning they do not
share weights and are not jointly optimized.
Figure~\ref{fig:forgenet_pipeline} illustrates the full pipeline from
data generation through training to cascading inference.

At each training step, only nodes satisfying $M_t = 1$ or $M_{t+1} = 1$
are passed into the network. These represent the nodes that are active in
either the current or the next frame. This air-pruning step reduces the effective token count from 262{,}144
to approximately 23\% of the full grid, eliminating gradient dilution
from empty regions and focusing the learning capacity on the physically
meaningful domain.
Pruning is determined once per batch using the original clean
ground-truth masks before any noise is introduced. Both training passes
within a batch operate on this same fixed pruned set.

Both models are built on the Transolver architecture~\cite{Wu2024}, a neural
operator designed for solving partial differential equations on irregular
geometries. This architectural choice is driven by a hard
practical constraint: the active metal region at every timestep
produces tens of thousands of tokens, and standard self-attention
scales quadratically with token count, making direct attention over all active
nodes computationally intractable. Transolver addresses this limitation
through a physics-attention mechanism that learns to group spatially and
physically similar nodes into $K$ fixed slice tokens. By computing
attention across these slices rather than across all $N$ nodes, the
complexity drops from $\mathcal{O}(N^2)$ to $\mathcal{O}(K^2)$ where
$K \ll N$. This allows the network to efficiently capture both localized
stress concentrations and global material flow.

\subsection{Training for Autoregressive Rollout Stability}
\label{sec:noise_implementation}
The core contribution of this work is a differentiated training strategy
designed specifically to counter the error accumulation failures inherent
in long-horizon autoregressive inference. Single-step supervised learning
alone cannot overcome this challenge: when each model feeds its own
predictions forward as inputs to the next step, small errors compound
exponentially. Without explicit training to recover from imperfect
inputs, the cascading models diverge catastrophically within tens of
timesteps. Our solution decomposes the two prediction tasks into separate
training regimes, each tailored to the failure mode it must prevent.

The NodeType model receives corrupted input at every training step. At
each timestep, 10\% of the input mask pixels are randomly inverted via
Bernoulli noise to simulate the prediction errors that inevitably
accumulate during autoregressive rollout. The model must learn to predict
the correct mask at $t+1$ despite receiving a partially corrupted mask at
$t$. The training objective combines weighted binary cross-entropy with
Dice loss to handle class imbalance across the sparse metal regions.
Additionally, gradient clipping (max norm $= 1.0$) is applied to stabilize
weight updates. This single-pass corruption strategy forces the network
to develop inherent error-correction capabilities, ensuring that the
model can recover from its own imperfect predictions during autonomous
inference.

The Stress model uses a two-pass regime within each batch to achieve a
different goal: maintaining single-step accuracy while building
tolerance on top of it. Pass~1 presents the model with clean stress
$\sigma_t$ and clean mask $M_t$ at time $t$, asking it to predict the
next stress $\sigma_{t+1}$. This pass computes standard MSE loss and updates the optimizer,
protecting the model's ability to predict accurately from correct
inputs. Following the training-noise strategy introduced in
MeshGraphNets~\cite{Pfaff2021}, where Gaussian noise is injected
into the input fields during training so the model learns to
recover from accumulated rollout error, Pass~2 introduces Gaussian
noise to the stress field

\begin{equation}
    \sigma_{t,\text{noisy}} = \sigma_t + \varepsilon,
    \qquad \varepsilon \sim \mathcal{N}(0,\, \sigma_{\text{noise}})
\end{equation}

Noise is applied only to active (metal) nodes; air nodes receive zero
noise. The target is also adjusted according to the Gaussian noise strategy:

\begin{equation}
    \text{target} = \sigma_{t+1} + (1 - \gamma)\cdot\varepsilon
\end{equation}

\begin{figure}[htbp]
    \centering
    \includegraphics[width=0.7\linewidth]{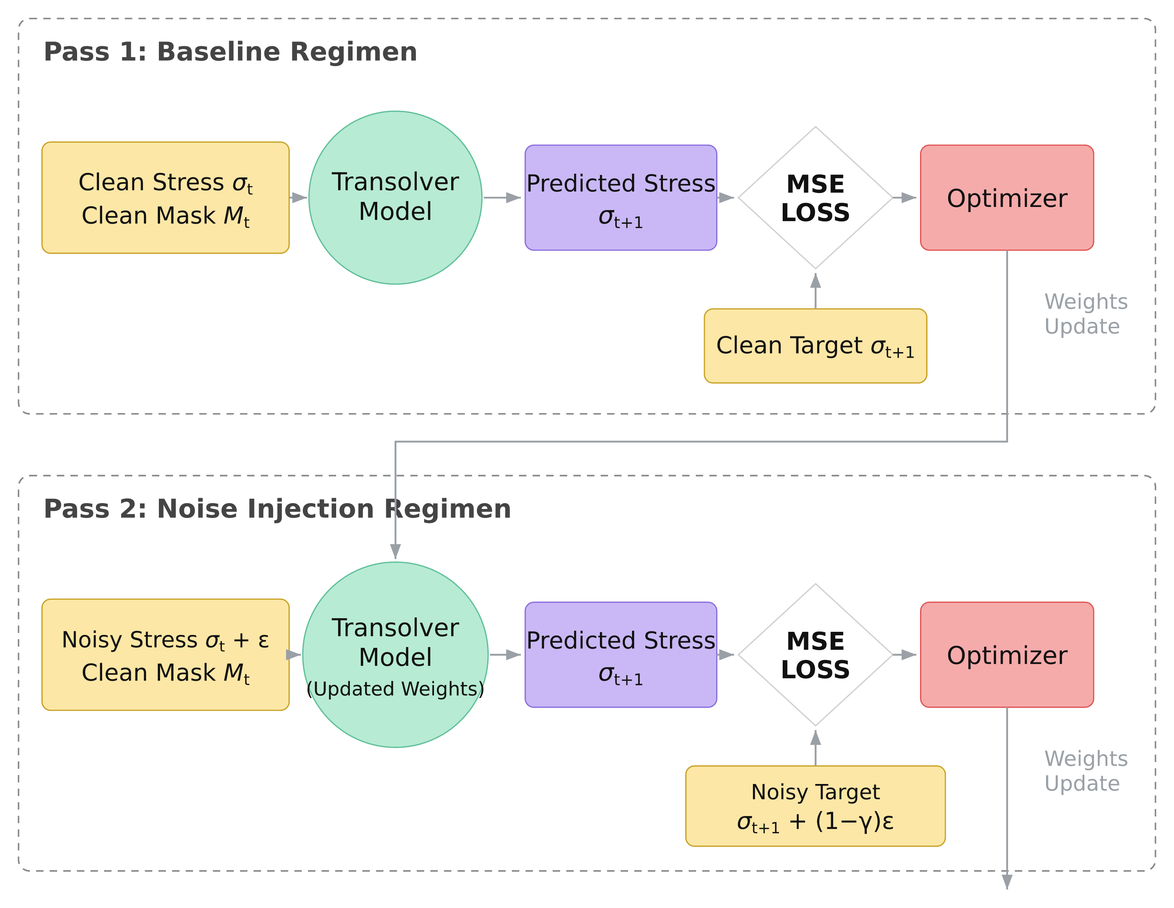}
    \caption{Dual-pass training scheme for the Stress model. Each batch
    undergoes two sequential forward-backward cycles on the same
    Transolver model. Pass~1 trains on clean inputs against the clean
    ground-truth target $\sigma_{t+1}$. Pass~2 trains on stress-noisy
    inputs against the shifted target
    $\sigma_{t+1} + (1-\gamma)\varepsilon$. Both passes update the same
    optimizer sequentially; Pass~2 begins from the weights already
    updated by Pass~1.}
    \label{fig:dualpass}
\end{figure}

This partial target shift tells the model to output slightly noisy
predictions from noisy input, not to perfectly denoise. Both passes
compute MSE loss and update the same optimizer sequentially, building
adversarial tolerance without auxiliary networks.
Figure~\ref{fig:dualpass} illustrates the dual-pass training scheme for
a single batch.

By embedding these recovery mechanisms directly into the training process, both models learn to self-correct. The NodeType model fixes shape distortions, and the Stress model suppresses stress drift.

\subsection{Inference: Single-Model Rollout and Dual-Model Cascading}

Single-model rollout is the simpler of the two inference configurations
and is used for controlled evaluation against the simulation
ground-truth. Given
the initial state $(\sigma_0, M_0)$, the stress model predicts
$\hat{\sigma}_1$. This output is immediately fed as the input for the
next step, yielding $\hat{\sigma}_2$, and so on for the full duration
of the forming sequence. In this mode, the activity mask $M_t$ at each
step is taken from the simulation ground-truth rather than being predicted.
This isolates the stress prediction accuracy from any
compounding boundary prediction error, making it the appropriate
configuration for evaluating rollout fidelity against the reference simulation.

Dual-model cascading inference is the fully autonomous configuration,
where no simulation data is available at inference time beyond the initial
state. Because the workpiece boundary $M_t$ changes shape at every
timestep as the metal deforms, predicting it independently is a
prerequisite for full autonomy. To achieve this, the stress model and
node-type model are chained sequentially at every step, as illustrated
in Figure~\ref{fig:forgenet_pipeline}.

Given the current state $(\sigma_t, M_t)$, the node-type model $F_M$
first predicts the boundary mask for the next step, producing
$\hat{M}_{t+1} = F_M(\sigma_t, M_t)$. Both the current mask $M_t$ and
the predicted mask $\hat{M}_{t+1}$ are then used to prune the grid down
to the active metal nodes for the upcoming step. Operating on this
pruned geometry, the stress model takes the current stress and current
mask as input to predict the next stress field:
$\hat{\sigma}_{t+1} = F_\sigma(\sigma_t,\, M_t)$. The
updated pair $(\hat{\sigma}_{t+1}, \hat{M}_{t+1})$ becomes the input
for the following iteration. This loop runs for the complete forming
sequence without any external FEM input. It is this cascading pipeline
that enables ForgeNet to function as a fully autonomous surrogate,
capable of reproducing the entire temporal stress field evolution of a
cold forging process from a single initial condition.

\section{Results and Discussion}

\subsection{Training Experiment Setup}
\label{sec:exp_setup}

The dataset comprised 9 training trajectories and 3 test trajectories,
each approximately 2000 timesteps long. All trajectories were projected
onto a fixed $512 \times 512$ Eulerian grid. Computation ran on a single
NVIDIA RTX 5090. NodeType is supervised
with weighted binary cross-entropy plus
Dice loss; Stress with mean squared error on active nodes. To reduce
training time, each trajectory was divided into two segments
covering steps 0 to 500 and 500 to 2000, with identically configured
models trained on each segment. Table~\ref{tab:hyperparams} lists the
full settings.

\begin{table}[htbp]
\centering
\small
\caption{Hyperparameter configurations for the NodeType and Stress models.}
\label{tab:hyperparams}
\begin{tabular*}{\linewidth}{@{\extracolsep{\fill}}lcc}
\toprule
\textbf{Hyperparameter} & \textbf{NodeType} & \textbf{Stress} \\
\midrule
\multicolumn{3}{l}{\textit{Shared Transolver architecture}} \\
\midrule
Transformer layers & \multicolumn{2}{c}{6} \\
Attention heads    & \multicolumn{2}{c}{8} \\
Hidden dimension   & \multicolumn{2}{c}{256} \\
Physics slices     & \multicolumn{2}{c}{32} \\
\midrule
\multicolumn{3}{l}{\textit{Shared training configuration}} \\
\midrule
Optimizer  & \multicolumn{2}{c}{AdamW} \\
Scheduler  & \multicolumn{2}{c}{Cosine Annealing w/ Warm Restarts} \\
           & \multicolumn{2}{c}{($T_0=10,\ T_{\text{mult}}=2$)} \\
Batch size & \multicolumn{2}{c}{1} \\
\midrule
\multicolumn{3}{l}{\textit{Model-specific training}} \\
\midrule
Learning rate  & $1 \times 10^{-3}$    & $5 \times 10^{-5}$ \\
Dropout        & 0.15                  & 0.20 \\
Loss function  & BCE + Dice            & MSE (active nodes) \\
Noise strategy & Bit-flip ($p=0.10$)   & Gaussian ($\sigma=5.62,\ \gamma=0.5$) \\
\bottomrule
\end{tabular*}
\end{table}

\subsection{Autoregressive Rollout: NodeType Model}
\label{sec:nodetype_alone}

The NodeType model was evaluated under full autoregressive rollout for
the complete 2000-step forming trajectory. At each step $t$, the model
received the reference stress field and its own predicted
mask from the previous step, predicting the boundary mask at $t{+}1$.

\begin{figure}[htbp]
    \centering
    \includegraphics[width=0.8\linewidth]{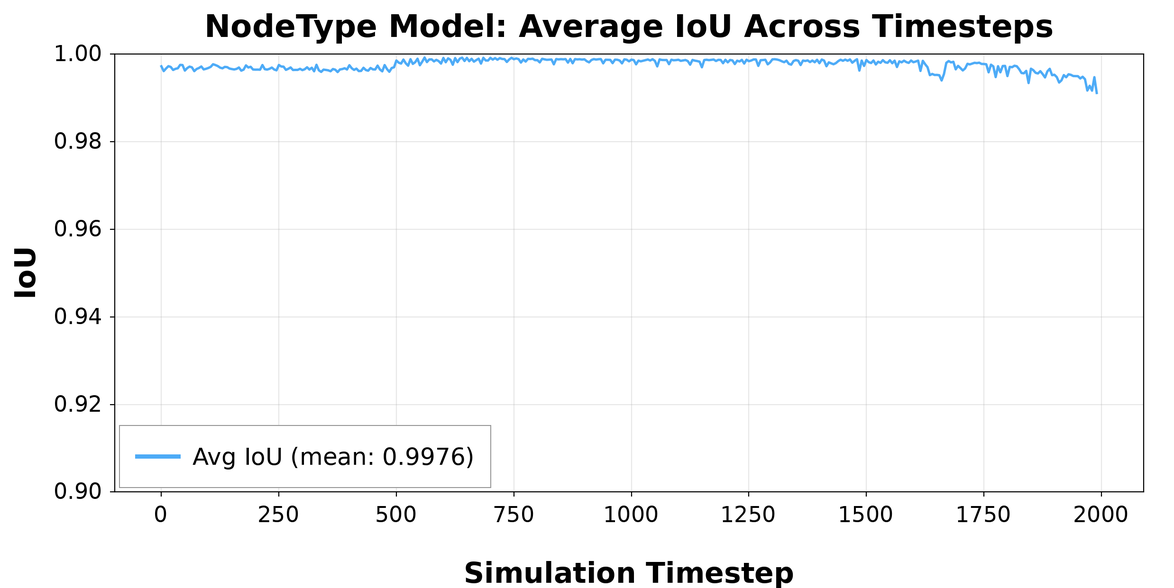}
    \caption{IoU of the NodeType-only autoregressive rollout across the full
    2000-step trajectory.
    IoU remains above 0.99 at every frame.}
    \label{fig:nodetype_iou}
\end{figure}

The model maintained nearly perfect prediction across the full trajectory.
Both IoU and pixel-wise accuracy remained above 0.99 at every evaluated
frame, with no progressive drift over time.
Figure~\ref{fig:nodetype_iou} plots the average IoU curve across three
test trajectories.

\begin{figure}[htbp]
    \centering
    \begin{subfigure}[b]{0.48\textwidth}
        \includegraphics[width=\linewidth]{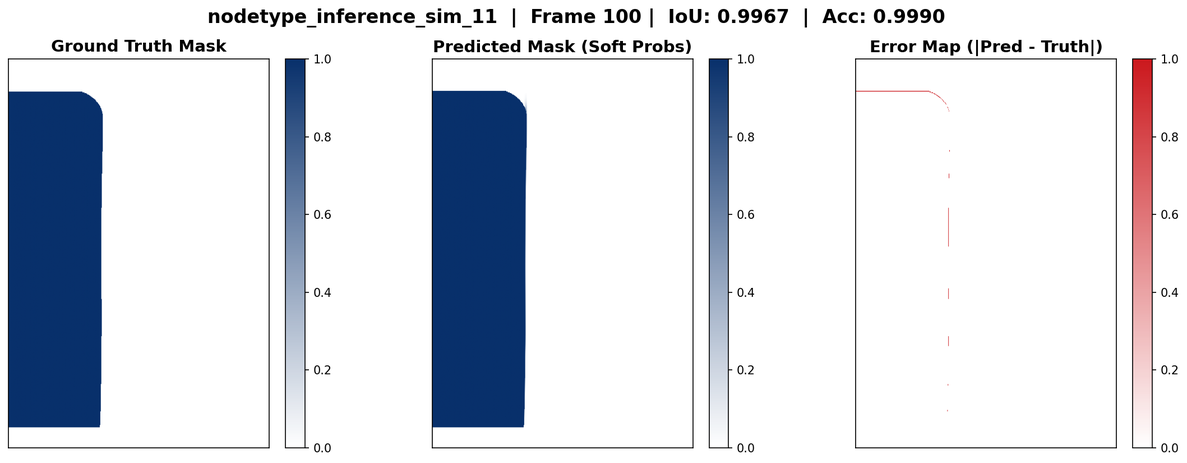}
        \caption{Step 100}
        \label{fig:mask_100}
    \end{subfigure}\hfill
    \begin{subfigure}[b]{0.48\textwidth}
        \includegraphics[width=\linewidth]{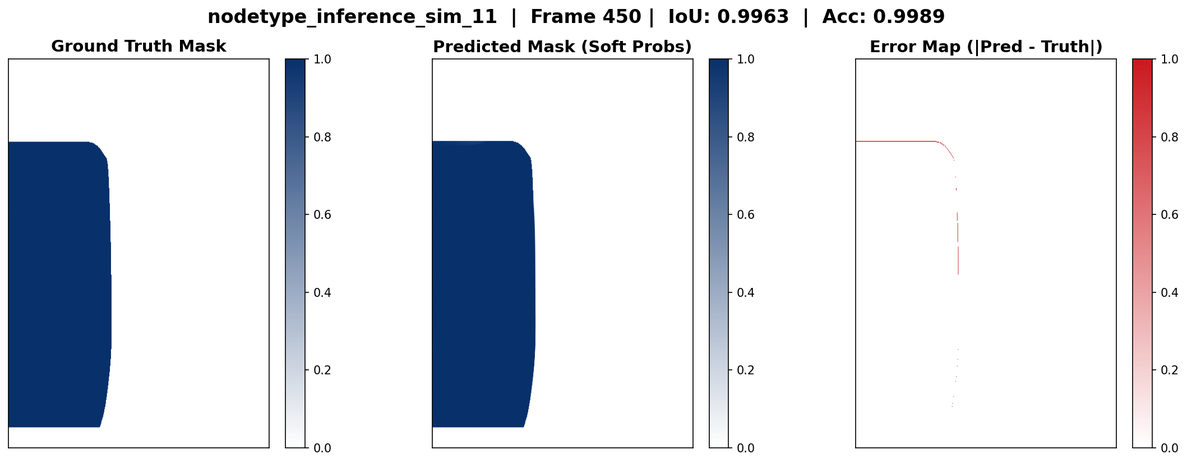}
        \caption{Step 450}
        \label{fig:mask_450}
    \end{subfigure}

    \vspace{0.6em}

    \begin{subfigure}[b]{0.48\textwidth}
        \includegraphics[width=\linewidth]{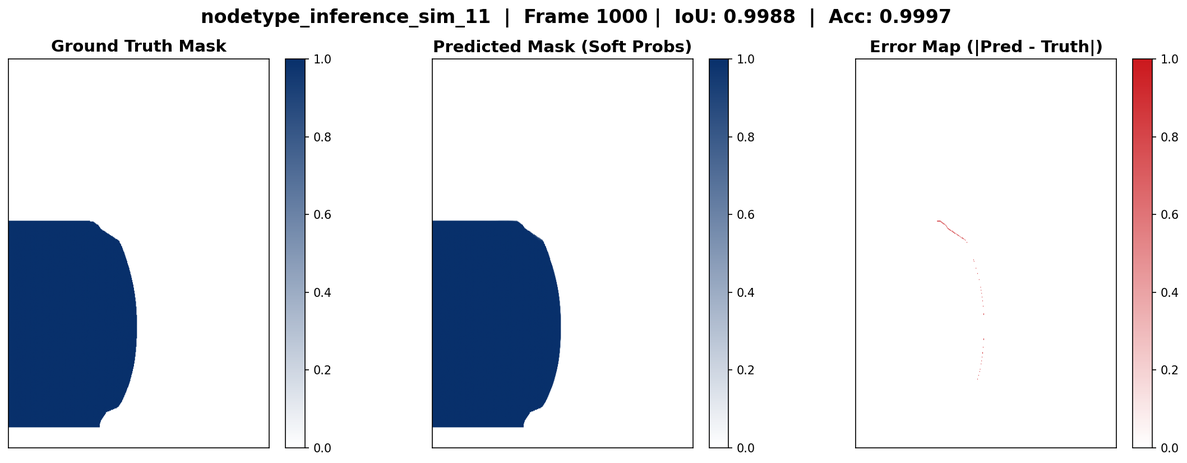}
        \caption{Step 1000}
        \label{fig:mask_1000}
    \end{subfigure}\hfill
    \begin{subfigure}[b]{0.48\textwidth}
        \includegraphics[width=\linewidth]{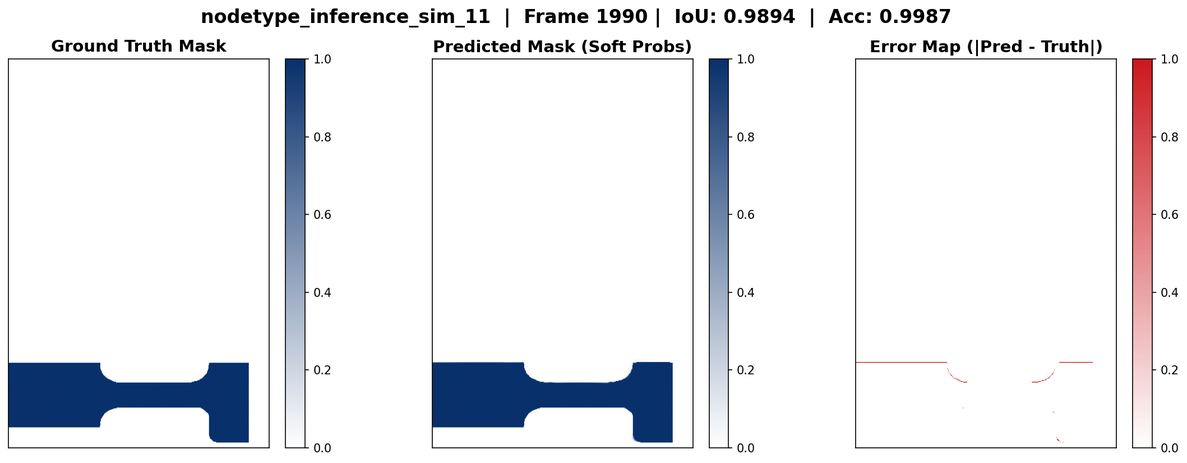}
        \caption{Step 1990}
        \label{fig:mask_1990}
    \end{subfigure}

    \caption{Predicted mask versus ground truth at four
    timesteps from the NodeType-only rollout (test trajectory~11). Each
    panel shows ground truth (left) and predicted mask (right).}
    \label{fig:nodetype_snapshots}
\end{figure}

Figure~\ref{fig:nodetype_snapshots} shows predicted versus ground-truth
masks at four timesteps across the full sequence.
Boundary geometry is recovered correctly at every snapshot, with no
visible deviation from the reference shape.

\subsection{Autoregressive Rollout: Stress Model}
\label{sec:stress_alone}
The Stress model was evaluated under the same autoregressive protocol.
At each step $t$, the model received the reference boundary mask and its own predicted stress from the previous step,
predicting the stress field at $t{+}1$.

\begin{figure}[htbp]
    \centering
    \includegraphics[width=0.8\linewidth]{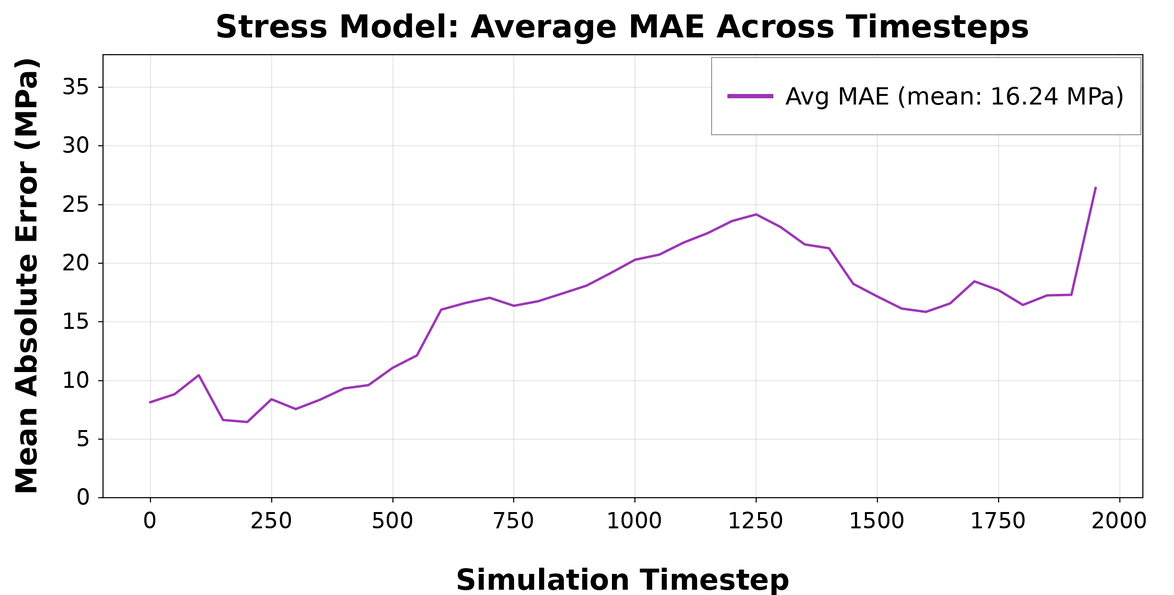}
    \caption{Mean absolute error of the Stress-only autoregressive rollout
    across the full 2000-step trajectory.}
    \label{fig:stress_mae}
\end{figure}

Averaged across three trajectories, the model achieved a mean MAE of
16.24~MPa, with individual trajectory MAEs of 13.74, 18.94, and
16.05~MPa. MAE remained below 10~MPa through step 500 and
drifted upward gradually through the remainder of the rollout,
staying bounded through the last timestep. The dual-pass noise
injection applied during training trained the model to tolerate
noisy stress inputs and self-correct, and that resilience carries
through the full rollout.
Figure~\ref{fig:stress_mae} plots the averaged MAE curve across
the three test trajectories.

\begin{figure}[htbp]
    \centering
    \begin{subfigure}[b]{0.48\textwidth}
        \includegraphics[width=\linewidth]{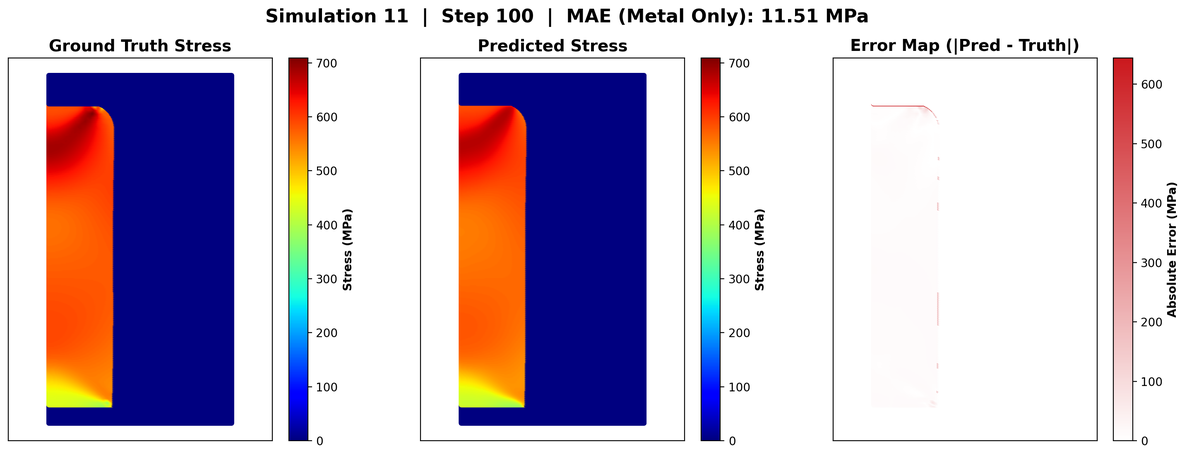}
        \caption{Step 100}
        \label{fig:stress_100}
    \end{subfigure}\hfill
    \begin{subfigure}[b]{0.48\textwidth}
        \includegraphics[width=\linewidth]{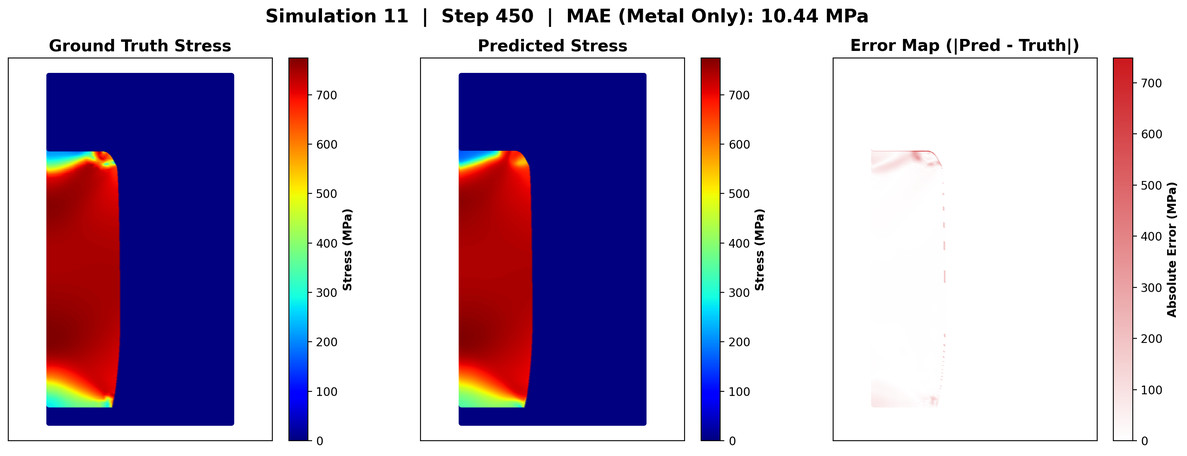}
        \caption{Step 450}
        \label{fig:stress_450}
    \end{subfigure}

    \vspace{0.6em}

    \begin{subfigure}[b]{0.48\textwidth}
        \includegraphics[width=\linewidth]{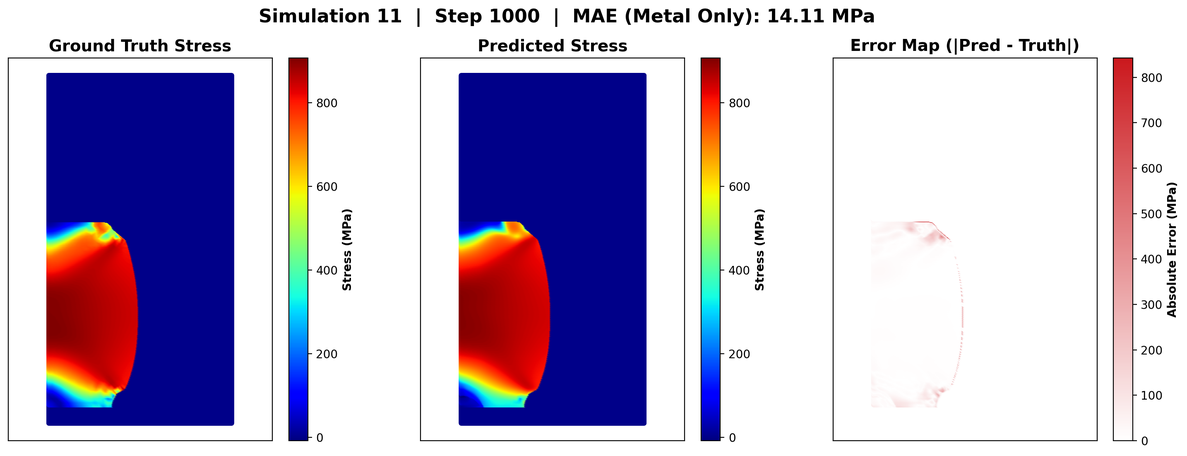}
        \caption{Step 1000}
        \label{fig:stress_1000}
    \end{subfigure}\hfill
    \begin{subfigure}[b]{0.48\textwidth}
        \includegraphics[width=\linewidth]{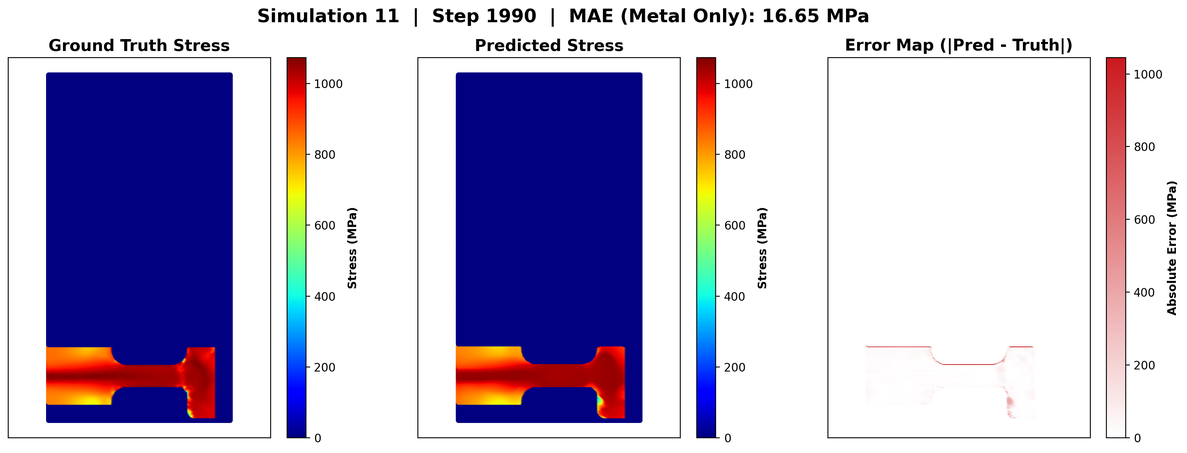}
        \caption{Step 1990}
        \label{fig:stress_1990}
    \end{subfigure}

    \caption{Predicted versus ground-truth stress field at four
    timesteps from the Stress-only rollout (test
    trajectory~11). Each panel shows ground truth (left) and predicted
    stress (right).}
    \label{fig:stress_snapshots}
\end{figure}

Figure~\ref{fig:stress_snapshots} shows predicted versus ground-truth
stress fields at four timesteps. The global stress
pattern is correctly reproduced throughout the entire 2000-step
sequence. Small local deviations, primarily located at the high-gradient
die contact zones, emerge during complex deformation phases but do not
disrupt the overall field stability.

\begin{table}[htbp]
\centering
\small
\caption{Average inference performance of the Stress and Node-Type models taken
across three unseen test simulations.}
\label{tab:inference_results}
\begin{tabular*}{\linewidth}{@{\extracolsep{\fill}}llc}
\toprule
\textbf{Model} & \textbf{Metric} & \textbf{Average} \\
\midrule
\multirow{3}{*}{\shortstack[l]{\textbf{Stress} \\ \textbf{Model}}}
    & RMSE (MPa)    & 51.18  \\
    & $R^2$         & 0.9245 \\
    & MAE (MPa)     & 16.24  \\
\midrule
\multirow{3}{*}{\shortstack[l]{\textbf{Node-Type} \\ \textbf{Model}}}
    & IoU           & 0.997 \\
    & F1-Score      & 0.998 \\
    & Accuracy      & 0.994 \\
\bottomrule
\end{tabular*}
\end{table}

Table~\ref{tab:inference_results} reports the average metrics for both models across three unseen test simulations (steps 0--2000). An $R^2$ score of 0.9245 and a 16.24~MPa MAE show that the stress model tracks true continuum mechanics closely despite training directly on non-linear implicit FEM data, rather than a superficial approximation of it. Likewise, the NodeType model's IoU and F1-score both exceeding 0.99 confirm that boundary geometry is reconstructed almost exactly.

\subsection{Coupled Autoregressive Inference}
\label{sec:cascade}
\begin{figure}[htbp]
\centering
\begin{subfigure}[b]{\linewidth}
    \centering
    \includegraphics[width=0.8\linewidth]{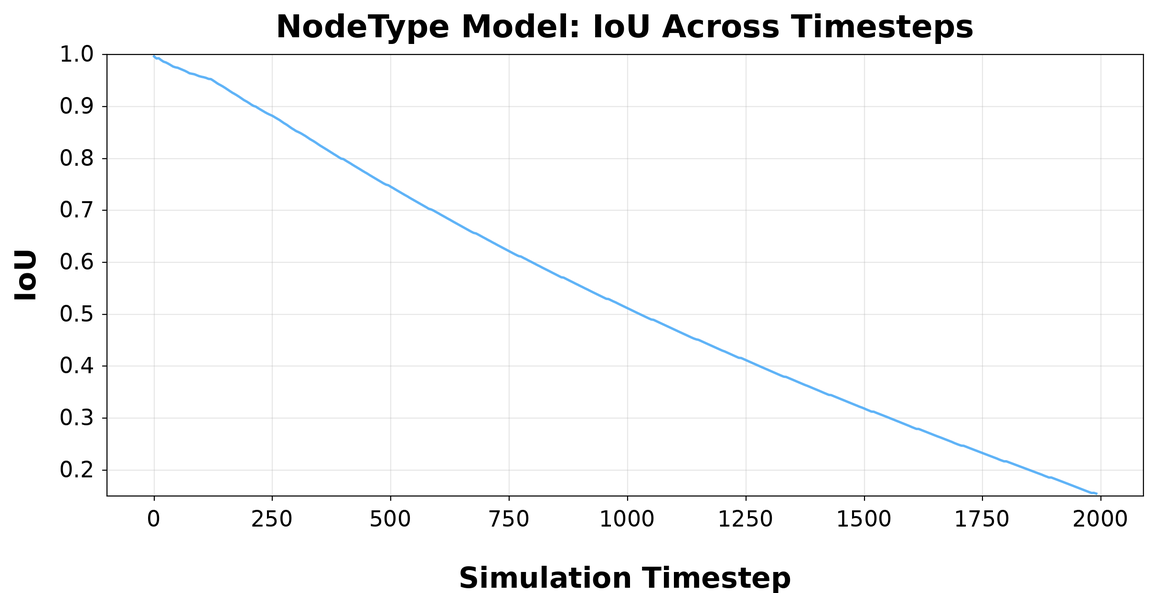}
    \caption{IoU collapse}
    \label{fig:cascade_iou}
\end{subfigure}

\vspace{0.35em}

\begin{subfigure}[b]{\linewidth}
    \centering
    \includegraphics[width=0.8\linewidth]{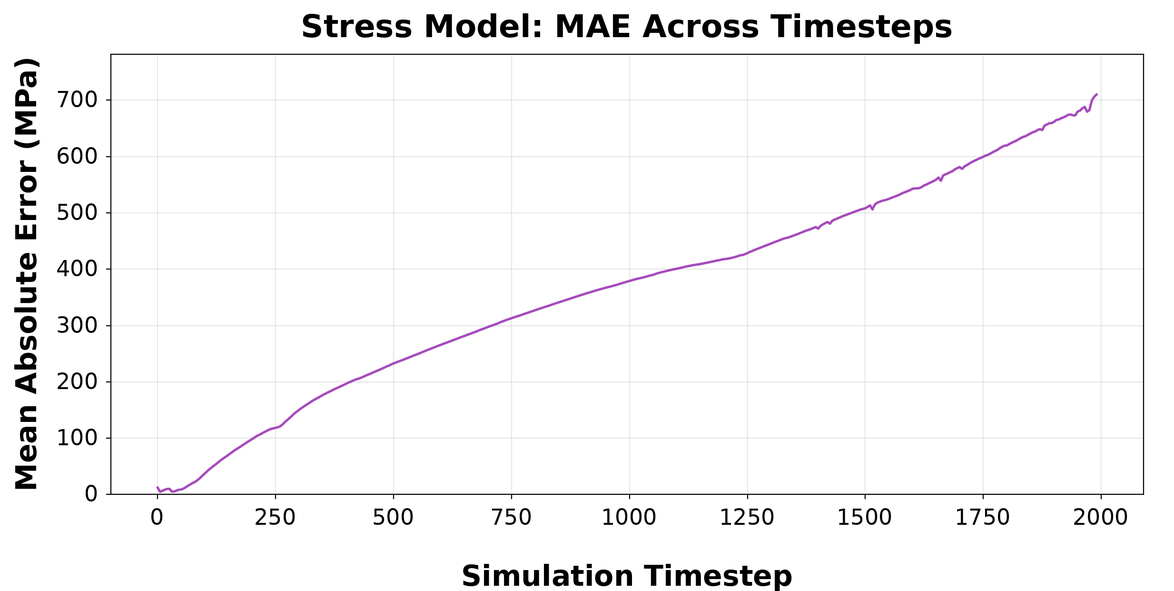}
    \caption{Stress MAE growth}
    \label{fig:cascade_mae}
\end{subfigure}

\caption{Coupled autoregressive rollout: IoU drops and stress MAE rises as the two models feed each other increasingly degraded inputs.}
\label{fig:cascade}
\end{figure}

The practical goal of a learned surrogate is to replace the FEM solver
entirely: given only the initial state, predict the full forming
sequence with no further ground-truth input. Having established that
each model is individually stable over the full 2000-step trajectory, the
natural next step is to chain them into a fully autonomous loop.
Both models were chained for the full forming sequence with no ground truth input beyond the initial state. At each step, the NodeType model
produced a binary mask, which was passed directly to the
Stress model alongside the previous-step stress prediction. The Stress
model then produced the next stress field, which fed back into the
NodeType model for the following step. The cascade ran autonomously for the full trajectory.
IoU collapsed across the rollout. It begins above 0.99 for the first
several steps, then dips and continues to fall through the remainder
of the trajectory, ending well below 0.20. Stress MAE grew over the
same horizon, with the final-step value approaching a substantial
fraction of the peak ground-truth stress. Figure~\ref{fig:cascade_iou} plots IoU and Figure~\ref{fig:cascade_mae} plots stress MAE, both against simulation timestep for the coupled rollout.

Each model is stable in isolation, but the
collapse only appears when the two are coupled. The failure is a
property of the interface, not of either network individually.
A diagnostic marker clarifies the mechanism: the predicted active node
count plateaus at approximately 80{,}000 from an earlier timestep, and
the predicted boundary itself remains essentially unchanged from this
point, while the ground-truth geometry continues to deform under the
forming process. The Stress model then operates over a structurally
wrong domain at every subsequent step, and the resulting stress field
corrupts the next NodeType prediction. This compounding error drives
the coupled system off the training manifold within the first hundred
steps.
The noise injection strategies train each model to tolerate corruption
on its own output channel, not the drifting errors arriving from the
other model's predictions. Resolving this instability requires both
models to see each other's outputs during training, either through
multi-step joint rollouts or by directly exposing the Stress model to
imperfect NodeType predictions.

\section{Limitations and Future Work}
\label{sec:limitations}

The dataset comprised nine training trajectories and three test
trajectories. This reflects the cost of generating FEM ground truth
for a surrogate modeling study, where each trajectory is itself a
2000-step physics simulation, but it is small by general machine
learning standards. Quantitative claims in this work are bounded by
this scale, and broader generalization conclusions would require a
substantially larger and more diverse training set.

The current framework operates on 2D axisymmetric geometries using a dataset based on variations of a single forging configuration (Figure~\ref{fig:dimensions_chart}). While this successfully demonstrates a proof-of-concept for handling transient data under adaptive remeshing, broadening the framework's scope introduces distinct scaling paths. First, variable materials (different alloy flow stress curves) and process parameters (such as die velocity or friction coefficients) can be directly embedded into the network as conditional inputs. Second, extending the model to full three-dimensional (3D) cold forging would require mapping data onto a 3D voxel grid or sparse convolutional network to handle multi-axial stress tensors. Finally, complex or multi-stage forming geometries can be accommodated by chaining the models sequentially, passing the terminal predicted state of one die station as the initial condition for the next.

The principal open challenge is coupled autoregressive stability. The
NodeType and Stress models are individually stable across the full
2000-step trajectory, each maintaining accurate prediction when
provided with ground-truth input on the channel it does not predict.
The full cascade, in which NodeType and Stress each consume the other
model's output at every step, does not retain this stability and
collapses within early steps. Resolving this
instability is the central open problem from this work.

An obvious extension is to train the two networks in a setting where
each is exposed to the other's predictions, either through unrolled
multi-step optimization or through a single unified architecture that
removes the inter-model interface. We leave both to follow-up work.

\section{Conclusion}
\label{sec:conclusion}

This paper presented a fixed-grid methodology for building autoregressive
surrogates in cold forging, a domain where adaptive remeshing destroys
the mesh correspondence that most data-driven models require. By
projecting each FEM timestep onto a $512 \times 512$ Eulerian grid
through Delaunay triangulation with alpha-shape filtering, we produced
temporally consistent spatial data from continuously remeshed
simulations.

Two independent Transolver-based models were trained on this
representation: a NodeType model for boundary prediction and a Stress
model for equivalent von Mises stress. Under autoregressive rollout,
the NodeType model maintained IoU above 0.99 and the Stress model held
mean absolute error below 2\% of peak stress, both sustained over the
full 2000-step forming sequence.

Coupling the two models into a fully autonomous loop revealed a
compounding error at the model interface, collapsing rollout quality
within the first hundred steps. This finding identifies the coupled
training problem as the remaining barrier to a standalone surrogate
for cold forging with adaptive remeshing.

\FloatBarrier
\noindent\begin{minipage}{\linewidth}
\section*{Nomenclature}
\begin{tabular}{@{}p{0.14\linewidth}p{0.8\linewidth}@{}}
\multicolumn{2}{@{}l}{\textit{Roman Letters}}\\
$E$ & Young's Modulus (MPa)\\
$K_{\text{hard}}$ & Material strength coefficient (MPa)\\
$M_t$ & Binary geometric activity mask at timestep $t$\\
$n$ & Strain hardening exponent\\
$N$ & Total number of projected grid pixels\\
\multicolumn{2}{@{}l}{\textit{Greek Letters}}\\
$\alpha$ & Alpha-shape geometric filter threshold parameter\\
$\varepsilon$ & Gaussian noise vector component\\
$\varepsilon_p$ & Equivalent plastic strain\\
$\nu$ & Poisson's ratio\\
$\sigma_f$ & True material flow stress (Pa)\\
$\sigma_t$ & Equivalent von Mises stress field matrix at timestep $t$\\
$\sigma_Y$ & Initial material yield stress (Pa)\\
\multicolumn{2}{@{}l}{\textit{Abbreviations}}\\
FEA & Finite Element Analysis\\
FEM & Finite Element Method\\
IoU & Intersection over Union\\
MAE & Mean Absolute Error\\
\end{tabular}
\end{minipage}

\end{document}